\documentclass{article}
\usepackage{arxiv}

\usepackage[utf8]{inputenc} 
\usepackage[T1]{fontenc}    
\usepackage{url}            
\usepackage{booktabs}       
\usepackage{amsfonts}       
\usepackage{nicefrac}       
\usepackage{microtype}      
\usepackage{graphicx}
\usepackage{natbib}
\usepackage{doi}

\usepackage{multirow}
\usepackage{algpseudocode}
\usepackage{algorithm}
\usepackage{tikz}
\usepackage{amsmath,amssymb,amsthm,mathtools}
\usepackage{hyperref}       
\newtheorem{theorem}{Theorem}
\newtheorem{proposition}{Proposition}

\title{A Cost-Neutral Bias--Variance Score for Certified Video Restoration}

\author{
 Yuhao Wang \\
  National University of Defense Technology\\
  Changsha, China\\
  \texttt{wangyuhao24@nudt.edu.cn} \\
  \And
 Dongpo Yu \\
  National University of Defense Technology\\
  Changsha, China\\
  \texttt{yudongponudt@nudt.edu.cn} \\
  \And
 Tianjian Jiang \\
  National University of Defense Technology\\
  Changsha, China\\
  \texttt{jiangtianjian@nudt.edu.cn} \\
  \And
 Yuanxi Peng \\
  National University of Defense Technology\\
  Changsha, China\\
  \texttt{pyx@nudt.edu.cn} \\
}

\date{}

\begin{document}

\maketitle

\begin{abstract}
Flow-matching video restorers synthesize plausible frames, yet localized hallucinations require per-pixel reliability certificates. While multi-sample variance scores hit a structural ceiling---explaining only $14.7\%$ of squared null-space error on REDS $4\times$ and $37.3\%$ on synthetic data---extending finite-sample guarantees to generative video also demands multi-scale calibration under spatio-temporal dependence. We pair a two-split conformal prediction and conditionally-calibrated CRC framework over joint video--latent--probe tuples with $U_{\mathrm{BV}}$, a cost-neutral ($1\times$) bias--variance score that reuses the same $K=8$ flow draws and fits a non-negative ridge regressor exclusively on held-out validation data over seven ensemble and null-space-projected mean features, including a $7\times 7$ gradient envelope, to predict full-space pixel error. Across real-world degradations, $U_{\mathrm{BV}}$ outperforms score-free constant intervals at $\alpha=0.10$ across every spatial granularity, raises REDS $4\times$ mean per-tuple AUROC from $0.742$ to $0.804$, and lifts $2\%$ CRC acceptance from $0\%$ to $37.15\%$ on REDS $4\times$ and from $64.39\%$ to $71.75\%$ under blur. $U_{\mathrm{BV}}$-masked hybrid fusion certifies $91.4\%$ of pixels at a $5\%$ budget and improves LPIPS over JVP masking at matched acceptance, while temporal motion remains an open boundary ($0.494$ AUROC vs.\ $0.995$ on texture).
\end{abstract}

\section{Introduction}
\label{sec:intro}

Conditional flow-matching and diffusion restorers can synthesize visually convincing video frames, yet this visual plausibility is precisely what makes hallucinated textures treacherous~\cite{lipman2022flow,liu2022rectified,cao2026litevsr,chen2025stcdit,cohen2024looks,ren2025hallucination,ryou2026vha}. Because localized fabrications can coexist with accurate pixels---creating silent reliability hazards whenever restored videos inform downstream decisions---aggregate frame- or video-level quality metrics operate at the wrong granularity. Ensuring trustworthy restoration therefore requires calibrated, per-pixel reliability certificates.

Existing per-pixel uncertainty scores for generative restorers, including multi-sample ensemble variance and Hutchinson-probe JVP sensitivity, are driven by latent-sampling perturbations. Applying an exact Frobenius bias--variance decomposition to the observation null-space error reveals that perturbation-based scores capture only stochastic sampling spread while remaining blind to systematic reconstruction bias. Consequently, when normalized under conformal calibration, even isolated low-variance, high-bias pixels can inflate the certified radius of an entire spatial region, causing variance-only scoring to stall in the low-risk regime.

To close this gap with finite-sample guarantees, we pair a joint video calibration framework with a zero-overhead bias-aware score. Specifically, we formulate exchangeability over video--latent--probe tuples across two disjoint calibration splits to certify multi-scale spatial intervals and selective risk. Within this framework, we introduce $U_{\mathrm{BV}}$, a cost-neutral ($1\times$) non-negative ridge predictor fitted strictly on held-out validation data over seven ensemble and null-space-projected mean features, and use it to guide CRC-masked hybrid fusion with a deterministic fallback.

Our contributions are threefold:
\begin{itemize}
    \item \textbf{A structural bias--variance ceiling.} By deriving an exact Frobenius error decomposition in the observation null space alongside a unit-quantile inflation bound, we show that perturbation-based scores capture only stochastic variance while remaining blind to systematic bias ($85.3\%$ of null-space squared error on REDS $4\times$; $62.7\%$ on synthetic), explaining why they stall at low risk.
    \item \textbf{Certified multi-scale video calibration.} We formulate exchangeability jointly over video--latent--probe tuples across two disjoint calibration splits and establish finite-sample guarantees for marginal pixel coverage, simultaneous spatial-unit coverage (patch, frame, and full video), pooled constant thresholds, and selective conformal risk control (CRC)~\cite{vovk2005,lei2018,angelopoulos2024crc}, extending conformal certification to generative video under arbitrary spatio-temporal dependence.
    \item \textbf{A cost-neutral bias-aware score.} We propose $U_{\mathrm{BV}}$, which reuses the existing $K=8$ draws ($1\times$ inference cost) and fits a non-negative ridge regression over seven ensemble and projected-mean statistics (including a $7\times 7$ edge-halo gradient envelope). Across real degradations at $\alpha=0.10$, $U_{\mathrm{BV}}$ outperforms score-free constant intervals across every spatial granularity, lifts $2\%$ CRC acceptance from $0\%$ to $37.15\%$ on REDS $4\times$ ($64.39\%\to 71.75\%$ under blur), and certifies $91.4\%$ of pixels in hybrid fusion at a $5\%$ budget (improving LPIPS over JVP masking), while delineating synthetic full-video and temporal motion boundaries ($0.995$ texture vs.\ $0.494$ motion AUROC).
\end{itemize}

\section{Related Work}
\label{sec:related}

\paragraph{Generative video restoration and hallucination assessment.}
Generative priors powered by conditional flow matching and diffusion have become the prevailing paradigm for video super-resolution and restoration~\cite{lipman2022flow,liu2022rectified,cao2026litevsr,chen2025stcdit,han2025dc,chen2026fastvr}. While such priors synthesize crisp textures, they frequently hallucinate visually plausible yet structurally unfaithful details~\cite{cohen2024looks}. Standard evaluation protocols rely on aggregate distortion metrics (PSNR, SSIM), perceptual similarities such as LPIPS~\cite{zhang2018unreasonable}, or sequence-level distributional distances (FVD), all of which average away localized artifacts. Complementary hallucination detectors and scores~\cite{ren2025hallucination,ryou2026vha} target image-level or semantic fidelity rather than equipping restored videos with calibrated, per-pixel error bounds.

\paragraph{Observation geometry and null-space methods.}
To localize where restorations can drift without contradicting measurements, the degradation operator partitions the signal space into an observable range and an unobservable null space, where the damped null-space projector complements the classical model-resolution matrix~\cite{menke2018}. Because this null space is unconstrained by the measurement, error there is dominated by bias rather than sampling noise. Recent zero-shot and data-consistency diffusion solvers exploit related range--null-space decompositions to project intermediate iterates onto the measurement-consistent subspace~\cite{kawar2022denoising,wang2022zero}. Rather than constraining the generative trajectory during sampling, we repurpose null-space geometry---combined with bias-aware ensemble statistics---to score local reconstruction risk and certify output pixels.

\paragraph{Conformal UQ and selective restoration.}
Split conformal prediction (CP) delivers distribution-free, finite-sample marginal coverage~\cite{vovk2005,lei2018} and has recently been extended to pixel-wise intervals in image inverse problems~\cite{ye2025qutcc,ekmekci2025conformalized}. Conformal risk control (CRC) generalizes CP to bound expected selective loss among accepted predictions~\cite{angelopoulos2024crc}. In parallel, selective video restoration schemes~\cite{chen2026selective,qu2026copy} gate generative synthesis via uncalibrated uncertainty or anomaly cues rather than per-pixel risk certificates, whereas moving from images to generative video introduces stochastic trajectories, auxiliary probes, and spatio-temporal correlations across spatial scales. Restoration uncertainty is also commonly estimated from ensemble or sampling variance~\cite{lakshminarayanan2017,gal2016}, which measures stochastic spread while leaving deterministic bias unmodeled.

Taken together, prior work leaves three interconnected gaps: (1) null-space projections enforce data consistency without certifying output pixels; (2) image-level conformal and selective video schemes do not calibrate joint video--latent--probe tuples across spatial scales; and (3) perturbation-based dispersion proxies remain blind to systematic bias. Our work closes all three.

\section{Method}
\label{sec:method}



\subsection{Observation Null Space}
Let $\mathbf{X}\in[0,1]^{T\times H\times W\times C}$ denote the clean video sequence and $\mathbf{Y}=\mathcal{A}(\mathbf{X})+\boldsymbol{\epsilon}$ its degraded observation, where $\mathcal{A}$ is a differentiable forward operator and $\boldsymbol{\epsilon}$ is bounded measurement noise. Locally around a restoration $\hat{\mathbf{X}}$, perturbations unsupported by the observation $\mathbf{Y}$ lie in the kernel of the Jacobian $J_{\mathcal{A}}(\hat{\mathbf{X}})=\partial\mathcal{A}/\partial\hat{\mathbf{X}}$. To isolate this unobservable subspace, we employ the damped null-space projector
\begin{equation}
P_{\mathrm{null}}(\hat{\mathbf{X}})=\mathbf{I}-J_{\mathcal{A}}^\top\!\left(J_{\mathcal{A}}J_{\mathcal{A}}^\top+\mu\mathbf{I}\right)^{-1}J_{\mathcal{A}},
\label{eq:projector}
\end{equation}
which corresponds to the complement of the classical model-resolution matrix~\cite{menke2018}, with $\mu>0$ setting the singular-value threshold below which directions are treated as unobservable.

\subsection{Conformal Intervals and CRC}
Consider an $M$-step Euler flow-matching restorer $\Phi^{(M)}_{0\to1}$ evaluated across $K$ independent latent draws $\{\mathbf{X}_0^{(k)}\}_{k=0}^{K-1}$, yielding restorations $\hat{\mathbf{X}}^{(k)}=\allowbreak\Phi^{(M)}_{0\to1}(\mathbf{X}_0^{(k)};\mathbf{Y})$ with draw $k=0$ returned as the point estimate $\hat{\mathbf{X}}=\hat{\mathbf{X}}^{(0)}$, and let $\boldsymbol{\Xi}$ denote any auxiliary random probes used by sampling-free baselines. To establish finite-sample guarantees, we formulate exchangeability over the joint tuple $\mathbf{W}=\big(\mathbf{X},\mathbf{Y},\allowbreak\{\mathbf{X}_0^{(k)}\}_{k=0}^{K-1},\allowbreak\boldsymbol{\Xi}\big)$ and partition the calibration data into two disjoint splits: $\mathcal{D}_{\mathrm{cal}}^{(1)}$ of size $N_1$ for interval quantile estimation, and $\mathcal{D}_{\mathrm{cal}}^{(2)}$ of size $N_2$ for selective risk thresholding.

Given any pre-fitted per-pixel uncertainty score $U$ (calibrated exclusively on a disjoint validation split $\mathcal{D}_{\mathrm{val}}$), calibration tuple $i\in\{1,\dots,N_1\}$, and target frame $\tau_0$, we define the normalized nonconformity residual
\begin{equation}
r^{(i)}(p,\tau_0)=\frac{\|\hat{x}^{(i)}_{\tau_0}(p)-x^{(i)}_{\tau_0}(p)\|_1}{U^{(i)}(p,\tau_0)+\eta},
\end{equation}
where $\hat{x}^{(i)}$ is the returned restoration (draw $0$), $x^{(i)}$ is the ground-truth video of tuple $i$, and $\eta>0$ is a stabilization offset selected on $\mathcal{D}_{\mathrm{val}}$. Setting $\hat q_{1-\alpha}(p,\tau_0)$ to the $\lceil(N_1+1)(1-\alpha)\rceil$-th smallest value of $\{r^{(i)}(p,\tau_0)\}_{i=1}^{N_1}$ (taking $\hat q_{1-\alpha}=+\infty$ if $\lceil(N_1+1)(1-\alpha)\rceil>N_1$) defines the certified prediction region
\begin{equation}
\mathcal{C}_\alpha(p,\tau_0)=\Big\{x\in[0,1]^C:\|\hat x_{\tau_0}(p)-x\|_1\le U_\alpha(p,\tau_0)\Big\},
\end{equation}
where $U_\alpha(p,\tau_0)=\hat q_{1-\alpha}(p,\tau_0)\big(U(p,\tau_0)+\eta\big)$ denotes the calibrated conformal radius, reducing $\mathcal{C}_\alpha$ to a clipped scalar interval when $C=1$.

\begin{theorem}[Marginal coverage]
\label{thm:coverage}
Under exchangeability of $\mathbf{W}$, for any $\alpha\in(0,1)$, pixel $p$, and frame $\tau_0$,
\begin{equation}
1-\alpha\le\mathbb{P}\big(x^{\mathrm{test}}_{\tau_0}(p)\in\mathcal{C}_\alpha(p,\tau_0)\big)\le1-\alpha+\tfrac{1}{N_1+1}.
\label{eq:coverage}
\end{equation}
\end{theorem}

When a single threshold $q$ is shared across all $P=THW$ space--time pixels (suppressing $\tau_0$ where clear from context), tuple-average miscoverage is controlled via the pooled CRC rule in Proposition~\ref{prop:pooled}. Conversely, for adaptive spatial-unit radii (e.g., patches, single frames, or full clips), we apply the same rank argument to the unit maximum $\max_{p\in u} r^{(i)}(p)$, yielding coverage that is simultaneous across all pixels within a spatial unit $u$ and marginal over tuples.

\begin{proposition}[Pooled and constant calibration]
\label{prop:pooled}
Let $\ell^{(i)}(q)=P^{-1}\sum_p\mathbb{I}(r^{(i)}(p)>q)$ and $\bar\ell_{N_1}(q)=N_1^{-1}\sum_{i=1}^{N_1}\ell^{(i)}(q)$. With $\hat q=\inf\{q:\frac{N_1}{N_1+1}\bar\ell_{N_1}(q)+\frac{1}{N_1+1}\le\alpha\}$ and exchangeable tuples, $\mathbb{E}[\ell^{\mathrm{test}}(\hat q)]\le\alpha$ holds under arbitrary intra-video spatial dependence. The score-free constant interval arises as the special case $r^{(i)}(p)=\|\hat x^{(i)}(p)-x^{(i)}(p)\|_1$.
\end{proposition}

For selective pixel acceptance, let $\varepsilon_{\mathrm{pix}}$ denote the bad-pixel error tolerance, $\Delta^{(i)}(p)=\hat{x}^{(i)}(p)-x^{(i)}(p)$ the residual error, and $U_\alpha(p)$ the calibrated conformal radius from $\mathcal{D}_{\mathrm{cal}}^{(1)}$. On $\mathcal{D}_{\mathrm{cal}}^{(2)}$, the empirical selective risk of tuple $i\in\{1,\dots,N_2\}$ at acceptance threshold $\delta$ is
\begin{equation}
L^{(i)}(\delta)=\frac{\sum_p\mathbb{I}\big(U_\alpha^{(i)}(p)\le\delta\big)\,\mathbb{I}\big(\|\Delta^{(i)}(p)\|_1>\varepsilon_{\mathrm{pix}}\big)}{\max\big(1,\sum_p\mathbb{I}(U_\alpha^{(i)}(p)\le\delta)\big)}.
\label{eq:unaccept}
\end{equation}
The CRC threshold $\hat\delta$ is selected as the largest grid point $\delta\in\Delta_{\mathrm{cal}}$ (the set of radii observed on $\mathcal{D}_{\mathrm{cal}}^{(2)}$) whose nondecreasing envelope satisfies $\frac{N_2}{N_2+1}\bar L_{N_2}(\delta)+\frac{1}{N_2+1}\le\varepsilon_{\mathrm{risk}}$.

\begin{theorem}[Selective risk]
\label{thm:crc}
Conditioned on $\mathcal{D}_{\mathrm{cal}}^{(1)}$, if the tuples in $\mathcal{D}_{\mathrm{cal}}^{(2)}$ and the test tuple are exchangeable, then $\mathbb{E}[L^{\mathrm{test}}(\hat\delta)]\le\varepsilon_{\mathrm{risk}}$.
\end{theorem}

Given the flow restoration $\hat{x}$ and a deterministic fallback $x_{\mathrm{det}}(\mathbf{Y})$, this mask drives CRC-masked hybrid fusion pixel-wise via $x_{\mathrm{fused}}(p)=\hat{x}(p)$ if $U_\alpha(p)\le\hat\delta$ and $x_{\mathrm{det}}(p)$ otherwise, guaranteeing expected bad-pixel rate at most $\varepsilon_{\mathrm{risk}}$ among accepted generative pixels. Proofs of Theorems~\ref{thm:coverage}--\ref{thm:crc} and Proposition~\ref{prop:pooled} are provided in Appendix~\ref{app:proofs}.

\subsection{Bias--Variance Decomposition}
Treating $P_{\mathrm{null}}$ as fixed conditioned on $\mathbf{Y}$ (exact for linear degradations), define the null-space restoration error $\mathbf{E}=P_{\mathrm{null}}(\hat{\mathbf{X}}-\mathbf{X})$ and the systematic null-space bias $\mathbf{B}=P_{\mathrm{null}}(\mathbb{E}[\hat{\mathbf{X}}\mid\mathbf{Y}]-\mathbf{X})$. Applying the law of total variance yields the exact Frobenius identity
\begin{equation}
\mathbb{E}\big[\|\mathbf{E}\|_F^2\mid\mathbf{Y}\big]=\|\mathbf{B}\|_F^2+\sum_pV_{\mathrm{null}}^2(p),
\label{eq:biasvar}
\end{equation}
where $V_{\mathrm{null}}(p)=\big(\sum_c \mathrm{Var}_k[(P_{\mathrm{null}}\hat{x}^{(k)}_c)(p)]\big)^{1/2}$ denotes the channel-$\ell_2$ null-space ensemble standard deviation across the $K$ draws (using population variance for scoring, and suppressing the frame index where clear).

\begin{proposition}[Low-score, high-bias pixels govern the unit radius]
\label{prop:mechanism}
Decompose the pixel error into systematic bias and zero-mean sampling fluctuation as $\Delta(p)=\hat x(p)-x(p)=b_{\mathrm{pix}}(p)+\xi_{\mathrm{pix}}(p)$ with $\mathbb{E}[\xi_{\mathrm{pix}}\mid\mathbf{Y}]=\mathbf{0}$. For any spatial unit $u$ and any pixel $p_0\in u$,
\begin{equation}
\max_{p\in u}\frac{\|\Delta(p)\|_1}{U(p)+\eta}\ge
\frac{\|b_{\mathrm{pix}}(p_0)\|_1-\|\xi_{\mathrm{pix}}(p_0)\|_1}{U(p_0)+\eta}.
\end{equation}
\end{proposition}
The bound follows immediately from the reverse triangle inequality. Consequently, even a single pixel with small $U(p_0)$ and large bias $\|b_{\text{pix}}(p_0)\|_1$ can dictate the calibrated unit quantile and inflate the certified radius for every pixel in $u$. In the limit $\eta\to\infty$, the pixel ranking collapses to the score-free constant interval; as $\eta\to 0$, the penalty on low-$U$, high-bias pixels is maximized. 

\subsection{Cost-Neutral Bias--Variance Score}
\label{sec:ubv}
While Eq.~\eqref{eq:biasvar} explains why variance-only scores stall inside the null space, our certificate bounds the full-space $\ell_1$ error. Under noisy or convolutional degradations such as blur, the observable subspace also carries reconstruction error, and spatial edge halos frequently spread artifacts beyond the null-space support. Rather than estimating null-space bias in isolation, we therefore calibrate our score directly against the full-space error of the returned restoration.

Reusing the same $K=8$ draws, let $\bar{\mathbf{X}}=\frac{1}{K}\sum_{k=0}^{K-1}\hat{\mathbf{X}}^{(k)}$ be their mean and $\tilde{\mathbf{X}}=P_{\mathrm{null}}\bar{\mathbf{X}}$. We extract seven per-pixel features:
\begin{equation}
\begin{aligned}
\boldsymbol{\phi}=\Big[&V_{\mathrm{null}},\ \|\tilde{\mathbf{X}}\|_2,\ \|\nabla\tilde{\mathbf{X}}\|_2,\\
&\|\tilde{\mathbf{X}}_t-\tilde{\mathbf{X}}_{t-1}\|_2,\ \mathrm{std}^{\mathrm{vec}}_{3\times3}(\tilde{\mathbf{X}}),\ V_{\mathrm{raw}},\\
&\mathrm{Avg}_{7\times7}(\|\nabla\tilde{\mathbf{X}}\|_2)\Big],
\end{aligned}
\label{eq:features}
\end{equation}
where $V_{\mathrm{raw}}(p)=\big(\sum_c \mathrm{Var}_k[\hat{x}^{(k)}_c(p)]\big)^{1/2}$ is the raw full-space ensemble standard deviation. All linear and local spatial operators are applied channel-wise and aggregated via the channel $\ell_2$ norm to prevent signed-channel cancellation. Together, the seven features capture null-space spread, null-space energy of the projected ensemble mean, its spatial gradient magnitude, temporal frame-to-frame difference, local $3\times 3$ dispersion, full-space ensemble spread, and a $7\times 7$ spatial gradient envelope that accounts for nonlocal edge-halo errors missed by single-pixel gradients.

Using held-out validation data exclusively, we fit a non-negative linear predictor
\begin{equation}
U_{\mathrm{BV}}(p)=\max\!\big(10^{-3},\ w_0+\textstyle\sum_{j=1}^{7} w_j z_j(p)\big),\qquad w_j\ge 0,
\label{eq:ubv}
\end{equation}
where $z=(\boldsymbol{\phi}-\boldsymbol{\mu}_\phi)/\boldsymbol{\sigma}_\phi$ denotes feature-wise z-score standardization computed on a fixed $500$k-pixel validation subsample (seed $0$), and the regression target is the pixel-vector $\ell_1$ error $\|\hat{x}^{(0)}(p)-x(p)\|_1$ of the returned sample. We fit the weights via non-negative ridge regression ($\ell_2$ penalty $1.0$, enforcing $w_{1:7}\ge 0$ with an unconstrained intercept $w_0$). Because all features are derived from the existing $K=8$ ensemble, $U_{\mathrm{BV}}$ incurs a strict $1\times$ inference cost with no additional flow passes, Jacobian--vector products (JVPs), or Rademacher probes.

\section{Experiments}
\label{sec:exp}

\subsection{Setup}
\paragraph{Datasets and models.}
For synthetic evaluation, we generate $128\times128$, $T=8$ sequences with two rigid textured objects moving at $4$--$8$~px/frame behind a $28$-px central occluder ($21.9\%$ area), split into $800/150/100/100/100$ videos for train/val/$\mathcal{D}_{\text{cal}}^{(1)}$/$\mathcal{D}_{\text{cal}}^{(2)}$/test. Degradation applies $4\times$ box downsampling, Gaussian noise ($\sigma=0.02$), and constant $0.5$ fill inside the occluder. With low-resolution visibility mask $\mathbf{V}$ ($0$ on occluded blocks, $1$ elsewhere) and downsampling $D$, $J=\mathbf{V}D$ yields the exact joint projector $P_{\mathrm{null}}\mathbf{v}=\mathbf{v}-\mathrm{Up}\big(\mathbf{V}\odot\mathrm{Down}(\mathbf{v})\big)$ used throughout synthetic tests.

For real video, we train a $2.30\text{M}$-parameter 3D U-Net flow-matching model on $1{,}200$ clips from REDS train 030--095 ($15\text{k}$ steps) independently under three degradations: $4\times$ box downsampling ($26.97$~dB val PSNR), $9\times9$ Gaussian blur with $\sigma=1.5$ ($29.11$~dB), and antialiased $4\times$ bicubic downsampling ($26.45$~dB). The $30$ validation clips are split by a fixed permutation into $6/8/6/10$ clips for $\mathcal{D}_{\mathrm{val}}$/$\mathcal{D}_{\mathrm{cal}}^{(1)}$/$\mathcal{D}_{\mathrm{cal}}^{(2)}$/test (yielding $100$ video--latent--probe tuples per calibration/test split), strictly excluding REDS4.

\paragraph{Baselines.}
We compare $U_{\mathrm{BV}}$ ($1\times$ inference cost) against four uncertainty baselines: (i) a score-free \textbf{Constant} interval ($r^{(i)}(p)=\|\hat x^{(i)}(p)-x^{(i)}(p)\|_1$, calibrated via Proposition~\ref{prop:pooled}); (ii) $V_{\mathrm{raw}}$, the full-space ensemble standard deviation across $K$ flow draws; (iii) $V_{\mathrm{null}}$, the null-space ensemble standard deviation across the same $K$ draws; and (iv) $\mathcal{S}$, a sampling-free Hutchinson-probe JVP sensitivity baseline~\cite{hutchinson1990} ($1.5\times$ inference cost) computed over $R$ Rademacher probes $\boldsymbol{\Xi}=\{\boldsymbol{\xi}^{(r)}\}_{r=1}^{R}$ through the flow map $J_\Phi=\partial\hat{\mathbf{X}}/\partial\mathbf{X}_0$: $\mathcal{S}(p,\tau)=\big(R^{-1}\sum_{r=1}^{R}\big\|P_{\mathrm{null}} J_\Phi\boldsymbol{\xi}^{(r)}\big\|_{2,(p,\tau)}^2\big)^{1/2}$.

\paragraph{Calibration and evaluation protocol.}
Unless stated otherwise, we set the miscoverage level to $\alpha=0.10$, null-space damping to $\mu=10^{-3}$, Euler integration steps to $M=10$, ensemble size to $K=8$, probe count to $R=4$, and stabilization offset to $\eta=0.01$ (selected via leave-one-clip-out CRC at a $5\%$ risk budget). All $U_{\mathrm{BV}}$ parameters---including the ridge weights, feature standardization statistics, and $\eta$---are determined exclusively on $\mathcal{D}_{\mathrm{val}}$, leaving $\mathcal{D}_{\mathrm{cal}}^{(1)}$, $\mathcal{D}_{\mathrm{cal}}^{(2)}$, and the test split completely untouched. For selective risk control and error detection, bad pixels are defined by the pixel-vector $\ell_1$ threshold $\|\hat{x}(p)-x(p)\|_1>\varepsilon_{\mathrm{pix}}$, with $\varepsilon_{\mathrm{pix}}=0.35$ on REDS and $0.05$ on synthetic data.

\subsection{Absolute Radius and the Price of Simultaneity}
\begin{table}[htbp]
\centering
\small
\caption{Absolute unit radius at $\alpha=0.10$ (pixel-vector $\ell_1$; lower is better; scores use channel $\ell_2$). Parentheses: (simultaneous, marginal) coverage. Bold marks the smallest radius in each row. $U_{\mathrm{BV}}$ costs $1\times$; $\mathcal{S}$ costs $1.5\times$. Syn.=synthetic; Blur=Gaussian blur.}
\label{tab:e1}
\resizebox{\textwidth}{!}{%
\begin{tabular}{llccccc}
\toprule
Domain & Unit & Constant & $\mathcal{S}$ & $V_{\mathrm{raw}}$ & $V_{\mathrm{null}}$ & $U_{\mathrm{BV}}$ \\
\midrule
Syn. & $8\times8$ & 0.064 (0.909,0.912) & 0.051 (0.901,0.908) & 0.033 (0.899,0.908) & 0.034 (0.900,0.909) & \textbf{0.031} (0.901,0.910) \\
 & $16\times16$ & 0.163 (0.912,0.912) & 0.111 (0.898,0.908) & 0.046 (0.894,0.908) & 0.048 (0.893,0.909) & \textbf{0.042} (0.894,0.910) \\
 & Frame & 0.871 (0.928,0.912) & 1.053 (0.897,0.908) & 0.731 (0.889,0.908) & 0.694 (0.890,0.909) & \textbf{0.663} (0.886,0.910) \\
 & Video & \textbf{0.907} (0.950,0.912) & 1.394 (0.930,0.908) & 1.124 (0.930,0.908) & 1.071 (0.930,0.909) & 1.035 (0.910,0.910) \\
\midrule
REDS $4\times$ & $8\times8$ & 0.717 (0.861,0.889) & 0.801 (0.882,0.888) & 0.710 (0.880,0.887) & 0.713 (0.882,0.887) & \textbf{0.627} (0.886,0.889) \\
 & $16\times16$ & 0.898 (0.847,0.889) & 1.038 (0.873,0.888) & 0.904 (0.872,0.887) & 0.908 (0.873,0.887) & \textbf{0.781} (0.875,0.889) \\
 & Frame & 1.505 (0.850,0.889) & 1.785 (0.799,0.888) & 1.503 (0.810,0.887) & 1.551 (0.837,0.887) & \textbf{1.290} (0.851,0.889) \\
 & Video & 1.786 (0.880,0.889) & 2.214 (0.810,0.888) & 1.888 (0.830,0.887) & 1.860 (0.850,0.887) & \textbf{1.466} (0.810,0.889) \\
\midrule
Blur & $8\times8$ & 0.568 (0.872,0.891) & 0.567 (0.880,0.888) & 0.512 (0.883,0.888) & 0.512 (0.883,0.889) & \textbf{0.493} (0.885,0.889) \\
 & $16\times16$ & 0.714 (0.865,0.891) & 0.709 (0.873,0.888) & 0.639 (0.879,0.888) & 0.630 (0.874,0.889) & \textbf{0.610} (0.880,0.889) \\
 & Frame & 1.323 (0.855,0.891) & 1.213 (0.856,0.888) & 1.063 (0.827,0.888) & 1.033 (0.826,0.889) & \textbf{0.995} (0.819,0.889) \\
 & Video & 1.667 (0.880,0.891) & 1.446 (0.850,0.888) & 1.297 (0.840,0.888) & 1.293 (0.870,0.889) & \textbf{1.193} (0.780,0.889) \\
\bottomrule
\end{tabular}
}
\end{table}

Table~\ref{tab:e1} reports calibrated simultaneous radii across spatial granularities at $\alpha=0.10$. On real video, $U_{\mathrm{BV}}$ is the only evaluated score that outperforms the score-free constant interval at every spatial unit, achieving the tightest bounds on both REDS $4\times$ and Gaussian blur---shrinking the full-video radius from $1.786$ to $1.466$ on REDS $4\times$ and from $1.667$ to $1.193$ on blur. By contrast, the synthetic benchmark marks a structural boundary: while $U_{\mathrm{BV}}$ remains tightest at patch and single-frame scales (e.g., halving the $8\times 8$ patch radius from $0.064$ to $0.031$), the constant interval becomes tighter at the full-video level ($0.907$ vs.\ $1.035$). Because far fewer synthetic channels exceed twice the sampling-noise floor ($39.6\%$ vs.\ $85.0\%$ on REDS $4\times$ in Table~\ref{tab:ceiling}), normalizing over an entire clip offers less leverage against extreme-value ratio inflation (Proposition~\ref{prop:mechanism}) than a uniform bound.

\subsection{Selective Acceptance and Its Boundary}

\begin{table}[htbp]
\centering
\caption{CRC accepted coverage @ per-tuple mean risk (\%), channel-$\ell_2$ scores. Risk is the Eq.~\eqref{eq:unaccept} macro mean over test tuples; 5\% cells slightly above budget are finite-sample fluctuation. Constant/random accept $0$ (budget below base bad rate $6.92/3.31/2.83/7.74\%$).}
\label{tab:crc}
\begin{tabular}{llccccc}
\toprule
Domain & $\epsilon$ & Const. & $\mathcal{S}$ & $V_{\mathrm{raw}}$ & $V_{\mathrm{null}}$ & $U_{\mathrm{BV}}$ \\
\midrule
REDS $4\times$ & $2\%$ & 0 & 0 & 0 & 0 & \textbf{37.15 @1.35} \\
 & $5\%$ & 0 & 81.26 @5.03 & 88.28 @5.22 & 89.23 @5.29 & \textbf{91.42 @5.19} \\
Blur & $2\%$ & 0 & 29.59 @1.29 & 70.36 @1.39 & 64.39 @1.40 & \textbf{71.75 @1.33} \\
Bicubic & $2\%$ & 0 & 0.43 @1.43 & 26.85 @1.40 & 22.38 @1.26 & \textbf{33.09 @1.38} \\
 & $5\%$ & 0 & 81.77 @5.11 & 84.98 @5.04 & 84.93 @5.05 & \textbf{85.58 @5.08} \\
Synthetic & $2\%$ & 0 & 96.07 @1.00 & 96.01 @0.85 & 96.03 @0.89 & 96.01 @0.85 \\
\bottomrule
\end{tabular}
\end{table}

Table~\ref{tab:crc} demonstrates the benefit of bias-aware scoring in the low-risk CRC regime. On REDS $4\times$ at a $2\%$ risk budget, the constant baseline, JVP sensitivity $\mathcal{S}$, and both variance-only scores fail to certify any pixels ($0\%$ acceptance), whereas $U_{\mathrm{BV}}$ certifies $37.15\%$ of pixels at a per-tuple mean risk of $1.35\%$. Across Gaussian blur ($2\%$) and bicubic downsampling ($2\%$ and $5\%$), $U_{\mathrm{BV}}$ consistently leads---lifting $2\%$ acceptance over $V_{\mathrm{null}}$ from $64.39\%$ to $71.75\%$ on blur and from $22.38\%$ to $33.09\%$ on bicubic---while matching the variance baselines on synthetic sequences ($96.01\%$).
\begin{figure}[t]
\centering
\includegraphics[width=0.98\linewidth]{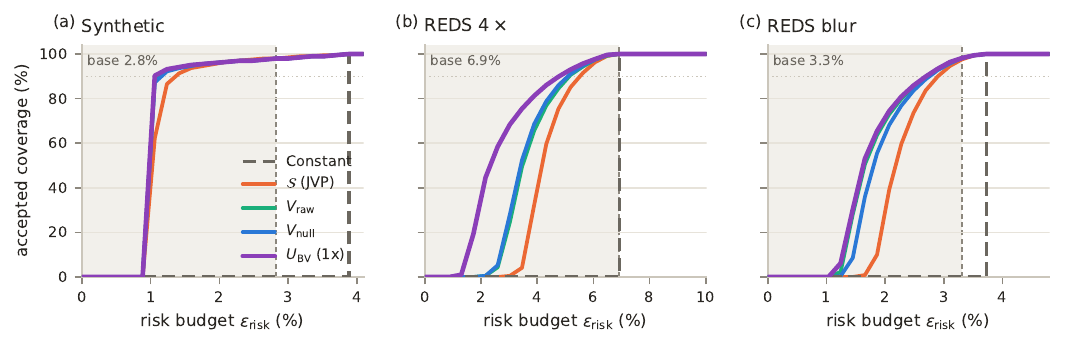}
\caption{CRC risk--coverage curves. $U_{\mathrm{BV}}$ (purple) accepts earlier than $V_{\mathrm{null}}$ on REDS $4\times$ and blur; at the $2\%$ budget on REDS $4\times$, $V_{\mathrm{null}}$ is still at $0$ while $U_{\mathrm{BV}}$ reaches $37.1\%$.}
\label{fig:crc}
\end{figure}

Fig.~\ref{fig:crc} plots the full risk--coverage trajectories. Below each domain's base bad-pixel rate (shaded), the constant baseline remains at $0\%$, whereas $U_{\mathrm{BV}}$ (purple) forms the upper acceptance envelope on real video---lifting off earliest on both REDS $4\times$ (Fig.~\ref{fig:crc}b) and blur (Fig.~\ref{fig:crc}c) in the strict low-risk regime. On synthetic sequences (Fig.~\ref{fig:crc}a), all ensemble scores rise steeply and overlap near $\varepsilon_{\mathrm{risk}}\approx 1.0\%$, confirming parity near the noise floor.

\subsection{Bias--Variance Ceiling}
\begin{table}[htbp]
\centering
\caption{Exact Frobenius bias--variance decomposition at $K=32$ (synthetic uses $C=1$; REDS uses the channel-$\ell_2$ tensor). $>2\times$ floor: channels exceeding twice the $\chi^2_1$ noise floor vs.\ $15.7\%$ null rate.}
\label{tab:ceiling}
\begin{tabular}{lccc}
\toprule
Domain & $V^2$ share & Bias share & $>2\times$ floor \\
\midrule
Synthetic & 37.3\% & 62.7\% & 39.6\% vs.\ 15.7\% \\
REDS $4\times$ & 14.7\% & 85.3\% & 85.0\% vs.\ 15.7\% \\
\bottomrule
\end{tabular}
\end{table}

Table~\ref{tab:ceiling} quantifies the structural ceiling of variance-only scoring. On REDS $4\times$, ensemble variance accounts for only $14.7\%$ of the squared null-space error, leaving $85.3\%$ to systematic bias (with $85.0\%$ of null-space channels exceeding twice the $\chi^2_1$ noise floor vs.\ a $15.7\%$ reference rate), whereas variance contributes a larger $37.3\%$ share on synthetic sequences ($39.6\%$ above $2\times$ floor).

\begin{table}[htbp]
\centering
\caption{Euler-step sweep on synthetic sequences (fixed model, observation, and $x_0$ seeds). Bias share ($K=32$) and CRC2 are percent; AUROC is at $K=8$.}
\label{tab:steps}
\begin{tabular}{lcccccc}
\toprule
$M$ & Bias & $\mathcal{S}$ & $V_{\mathrm{null}}$ & $U_{\mathrm{BV}}$ & $\Delta_{\mathcal{S}-V}$ & $U_{\mathrm{BV}}$ CRC2 \\
\midrule
2 & 74.5 & 0.888 & 0.961 & \textbf{0.968} & $-0.073$ & 93.6 \\
5 & 66.1 & 0.960 & 0.977 & \textbf{0.979} & $-0.017$ & 96.0 \\
10 & 62.7 & 0.967 & 0.979 & \textbf{0.980} & $-0.011$ & 96.0 \\
20 & 60.8 & 0.970 & 0.979 & \textbf{0.980} & $-0.009$ & 96.0 \\
\bottomrule
\end{tabular}
\end{table}

To probe the discretization mechanism behind this ceiling, Table~\ref{tab:steps} varies the number of Euler integration steps $M$ on synthetic sequences. Reducing $M$ from $20$ to $2$ increases the systematic bias share from $60.8\%$ to $74.5\%$ due to coarser ODE discretization. Under this regime, the JVP score $\mathcal{S}$ degrades most sharply---its AUROC gap $\Delta_{\mathcal{S}-V}$ relative to $V_{\mathrm{null}}$ widens from $-0.009$ to $-0.073$---whereas $V_{\mathrm{null}}$ remains stable (AUROC $0.961$ at $M=2$ vs.\ $0.979$ at $M=10$) and $U_{\mathrm{BV}}$ stays above it (AUROC $0.968$ at $M=2$, $0.980$ at $M=10$; $2\%$ CRC acceptance, denoted CRC2, reaches $93.6\%$ at $M=2$ and $96.0\%$ at $M\ge 5$).

\subsection{Ablation}
\begin{table}[htbp]
\centering
\caption{Feature ablation (mean per-tuple AUROC and $2\%$ CRC acceptance). $U_{\mathrm{BV}}$ is our $1\times$ method; $+\,\mathcal{S}$ adds the JVP probe at $2.5\times$ cost. $^\dagger$One-feature ridge fit, whose scale differs slightly from raw $V_{\mathrm{null}}$ in Table~\ref{tab:crc}.}
\label{tab:ablate}
\begin{tabular}{lcccc}
\toprule
Configuration & REDS AUROC & REDS CRC2 & Blur AUROC & Blur CRC2 \\
\midrule
$V_{\mathrm{null}}$ only$^\dagger$ & 0.742 & 0 & 0.795 & 65.4 \\
w/o var.+envelope & 0.784 & 10.6 & 0.709 & 0.9 \\
w/o $V_{\mathrm{null}}$ & 0.804 & 35.6 & 0.816 & \textbf{72.4} \\
$U_{\mathrm{BV}}$ ($1\times$) & 0.804 & \textbf{37.1} & 0.818 & 71.8 \\
$+\,\mathcal{S}$ ($2.5\times$) & \textbf{0.806} & 24.9 & \textbf{0.822} & 68.8 \\
\bottomrule
\end{tabular}
\end{table}

Having established why variance alone stalls under finite-step discretization, Table~\ref{tab:ablate} ablates the core feature groups within $U_{\mathrm{BV}}$. Removing all variance features and the $7\times 7$ envelope (w/o var.+envelope) collapses $2\%$ CRC acceptance on blur to $0.9\%$, whereas relying on $V_{\mathrm{null}}$ alone yields $0\%$ acceptance on REDS $4\times$. Combining ensemble variance ($V_{\mathrm{null}}$ and $V_{\mathrm{raw}}$) with projected-mean statistics enables $U_{\mathrm{BV}}$ to leverage their complementary strengths across degradations---where $V_{\mathrm{raw}}$ drives performance under blur (w/o $V_{\mathrm{null}}$ retains $72.4\%$ CRC acceptance) and $V_{\mathrm{null}}$ sharpens detection under downsampling ($35.6\% \to 37.1\%$ on REDS $4\times$). Augmenting $U_{\mathrm{BV}}$ with the JVP probe ($+\,\mathcal{S}$) raises global AUROC slightly ($0.804 \to 0.806$ on REDS $4\times$; $0.818 \to 0.822$ on blur) at $2.5\times$ inference cost, but reduces $2\%$ CRC acceptance ($37.1\% \to 24.9\%$ on REDS $4\times$ and $71.8\% \to 68.8\%$ on blur), motivating us to keep $U_{\mathrm{BV}}$ probe-free and $1\times$ cost-neutral.

\subsection{CRC-Masked Fusion}

\begin{figure}[t]
\centering
\includegraphics[width=0.95\linewidth]{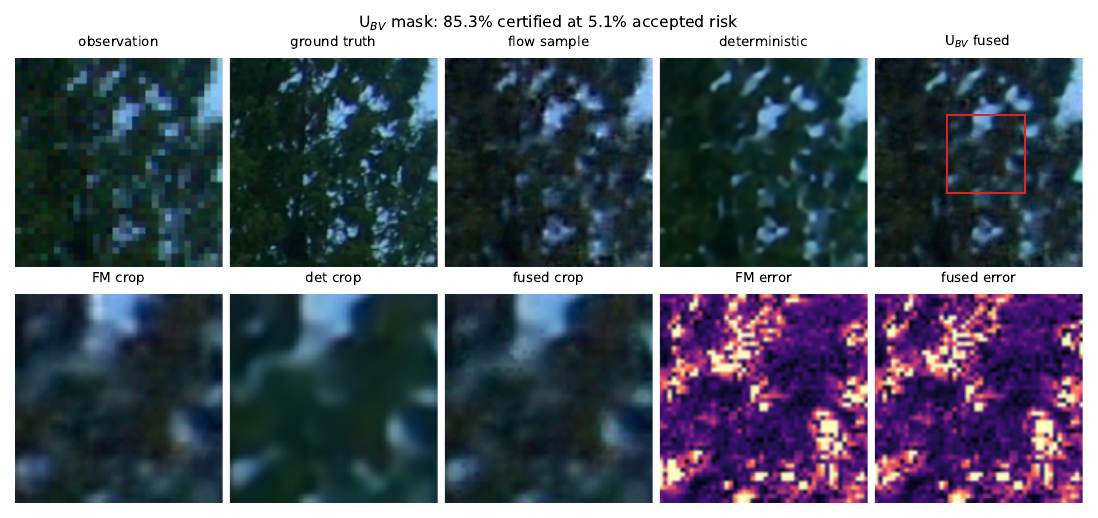}
\caption{$U_{\mathrm{BV}}$-masked CRC fusion on a REDS $4\times$ tuple ($85.3\%$ certified at $5.1\%$ accepted risk). Top: observation, ground truth, flow sample, deterministic fallback, fused output. Bottom: local crops and error maps. The mask keeps the flow sample where certified and substitutes the regressor elsewhere.}
\label{fig:fusion}
\end{figure}

We apply the CRC-masked hybrid fusion rule defined in Section~\ref{sec:method} using the flow sample $\hat{x}$ and a deterministic regressor fallback $x_{\mathrm{det}}$.

\begin{table}[htbp]
\centering
\caption{REDS $4\times$ fusion at $\varepsilon_{\text{pix}}=0.35$. The first $U_{\mathrm{BV}}$ row uses the $5\%$ risk budget; the second uses $4.0\%$ to match the $\mathcal{S}$ acceptance. Accepted is the certified pixel fraction.}
\label{tab:fusion}
\begin{tabular}{lcccc}
\toprule
Method & LPIPS & PSNR & Bad \% & Accepted \% \\
\midrule
Flow sample & 0.3985 & 23.85 & 6.92 & 100 \\
Deterministic & 0.3956 & \textbf{25.17} & 5.30 & 100 \\
Fused, $\mathcal{S}$ & 0.3636 & 24.44 & 5.94 & 81.3 \\
Fused, $V_{\mathrm{null}}$ & 0.3737 & 24.30 & 6.10 & 89.2 \\
Fused, $U_{\mathrm{BV}}$ ($5\%$) & 0.3695 & 24.27 & 6.11 & \textbf{91.4} \\
Fused, $U_{\mathrm{BV}}$ ($4\%$) & \textbf{0.3595} & 24.49 & 5.76 & 82.3 \\
\bottomrule
\end{tabular}
\end{table}

Table~\ref{tab:fusion} evaluates this fusion strategy on REDS $4\times$. At the $5\%$ risk budget, $U_{\mathrm{BV}}$-masked fusion certifies $91.4\%$ of all pixels---over $10$ percentage points more than the JVP baseline $\mathcal{S}$ ($81.3\%$)---while retaining sharper perceptual quality than either standalone model. When tightened to a $4.0\%$ risk budget to match the accepted pixel fraction of $\mathcal{S}$ ($82.3\%$ vs.\ $81.3\%$), $U_{\mathrm{BV}}$ outperforms $\mathcal{S}$ across all metrics, improving LPIPS~\cite{zhang2018unreasonable} ($0.3595$ vs.\ $0.3636$), PSNR ($24.49$ vs.\ $24.44$~dB), and the bad-pixel rate ($5.76\%$ vs.\ $5.94\%$). Rather than competing with the deterministic regressor on raw distortion ($25.17$~dB PSNR), the CRC certificate explicitly navigates the trade-off between certified coverage and perceptual quality: depending on the target risk budget, it either maximizes the fraction of certified generative pixels or delivers superior perceptual fidelity with substantially fewer bad pixels than the raw flow sample ($6.92\%$). Visually, Fig.~\ref{fig:fusion} confirms that the mask preserves crisp generative textures on reliable regions while substituting the safer deterministic fallback along uncertain edges.

\subsection{Structural Boundary: Texture vs.\ Motion}
\label{sec:boundary}
\begin{table}[htbp]
\centering
\caption{Synthetic detection (exact masked projector; RAFT motion labels). AUROC is per-video null label; texture/motion are probe labels; cost relative to variance.}
\label{tab:probe}
\begin{tabular}{lcccc}
\toprule
Score & AUROC & Texture & Motion & Cost \\
\midrule
$\mathcal{S}$ & 0.900 & 0.985 & 0.483 & $1.5\times$ \\
$V_{\mathrm{raw}}$ & 0.923 & \textbf{0.995} & 0.497 & $1\times$ \\
$V_{\mathrm{null}}$ & \textbf{0.946} & 0.994 & 0.497 & $1\times$ \\
$U_{\mathrm{BV}}$ & 0.945 & 0.995 & 0.494 & $1\times$ \\
\bottomrule
\end{tabular}
\end{table}

Table~\ref{tab:probe} probes the structural limits of uncertainty detection on synthetic sequences by evaluating AUROC against per-video null-space error labels decomposed into texture and motion components. While $U_{\mathrm{BV}}$ detects texture hallucinations almost perfectly ($0.995$), its performance on motion errors stays near chance ($0.494$), a limitation shared across all evaluated scores. Moreover, $U_{\mathrm{BV}}$ slightly trails $V_{\mathrm{null}}$ on global null-space ranking ($0.945$ vs.\ $0.946$) because its regression target is calibrated for certified full-space error rather than null-space ordering alone. Isolating temporal displacement errors with RAFT~\cite{teed2020raft} confirms that these local appearance-driven statistics capture spatial fidelity rather than coherent object motion. Combined with the constant-dominated full-video radii (Table~\ref{tab:e1}), this delineates a clear operational boundary for appearance-driven scoring.

\section{Conclusion}
\label{sec:conclusion}

Multi-sample variance scores face a fundamental structural ceiling in generative video restoration, explaining only $14.7\%$ of the squared null-space error on REDS $4\times$ while leaving the dominant systematic bias unmeasured. To deliver finite-sample guarantees across spatio-temporal scales, we paired two-split conformal and CRC calibration over joint video--latent--probe tuples with $U_{\mathrm{BV}}$, a cost-neutral ($1\times$) bias--variance score that reuses the same $K=8$ flow draws and fits a non-negative full-error predictor exclusively on held-out validation data. Across real-world degradations including REDS $4\times$ and Gaussian blur, $U_{\mathrm{BV}}$ outperforms score-free constant intervals at $\alpha=0.10$ across every spatial granularity, unlocks low-risk selective acceptance (lifting REDS $4\times$ acceptance at a $2\%$ risk budget from $0\%$ to $37.15\%$), and drives CRC-masked hybrid fusion that certifies $91.4\%$ of pixels at a $5\%$ budget or improves perceptual fidelity over JVP-based masking at matched acceptance. While coarse synthetic units remain constant-dominated and local appearance-driven statistics leave temporal motion error ($0.494$ AUROC) near chance compared to texture hallucination ($0.995$), our framework provides practitioners with a deployable statistical certificate and a concrete foundation for motion-aware video uncertainty modeling.

\bibliographystyle{unsrt}
\bibliography{references}

\appendix

\newpage

\section{Proofs of Theoretical Results}
\label{app:proofs}
Theorem and proposition numbers follow the main paper.

\begin{proof}[Proof of Theorem~1]
Fix a spatial coordinate $p$ and frame $\tau_0$. For each calibration tuple $\mathbf{W}^{(i)}=\big(\mathbf{X}^{(i)},\allowbreak\mathbf{Y}^{(i)},\allowbreak\{\mathbf{X}_0^{(i,k)}\}_{k=0}^{K-1},\allowbreak\boldsymbol{\Xi}^{(i)}\big)\in\mathcal{D}_{\mathrm{cal}}^{(1)}$ ($i\in\{1,\dots,N_1\}$) and the test tuple $\mathbf{W}^{\mathrm{test}}$, the nonconformity residual $r^{(i)}(p,\tau_0)$ is a deterministic function of $\mathbf{W}^{(i)}$ and the pre-fitted components---namely the flow restorer $\Phi^{(M)}_{0\to1}$, uncertainty score $U$, and stabilization offset $\eta$---obtained strictly on $\mathcal{D}_{\mathrm{train}}\cup\mathcal{D}_{\mathrm{val}}$, disjoint from $\mathcal{D}_{\mathrm{cal}}^{(1)}\cup\{\mathbf{W}^{\mathrm{test}}\}$. Because the tuples are exchangeable, the scalar residuals $\{r^{(i)}(p,\tau_0)\}_{i=1}^{N_1}\cup\{r^{\mathrm{test}}(p,\tau_0)\}$ remain exchangeable regardless of intra-video spatio-temporal correlation or non-stationarity.

If $\lceil(N_1+1)(1-\alpha)\rceil>N_1$ (equivalently $\alpha<\frac{1}{N_1+1}$), setting $\hat q_{1-\alpha}(p,\tau_0)=+\infty$ yields $\mathcal{C}_\alpha(p,\tau_0)=[0,1]^C$, so the coverage probability is $1\in[1-\alpha,\,1-\alpha+\frac{1}{N_1+1}]$. Otherwise, let $k=\lceil(N_1+1)(1-\alpha)\rceil\in\{1,\dots,N_1\}$. Because $x_{\tau_0}^{\mathrm{test}}(p)\in[0,1]^C$, intersecting the $\ell_1$-ball with $[0,1]^C$ preserves the containment event $\{x_{\tau_0}^{\mathrm{test}}(p)\in\mathcal{C}_\alpha(p,\tau_0)\}$, which is therefore equivalent to $\{r^{\mathrm{test}}(p,\tau_0)\le\hat q_{1-\alpha}(p,\tau_0)\}$~\cite{vovk2005,lei2018}. By the finite-sample rank lemma for exchangeable random variables, the rank of $r^{\mathrm{test}}$ among the $N_1+1$ residuals is uniform on $\{1,\dots,N_1+1\}$ (under randomized tie-breaking). Hence $\{r^{\mathrm{test}}(p,\tau_0)\le\hat q_{1-\alpha}(p,\tau_0)\}$ holds whenever the rank of $r^{\mathrm{test}}$ is at most $k$, giving the unconditional lower bound $k/(N_1+1)\ge 1-\alpha$; assuming almost-surely distinct residuals (no ties), equality holds:
\begin{equation}
\begin{aligned}
\mathbb{P}\big(r^{\mathrm{test}}(p,\tau_0)\le\hat q_{1-\alpha}\big)
&=\frac{\lceil(N_1+1)(1-\alpha)\rceil}{N_1+1}\\
&\in\Big[1-\alpha,\;1-\alpha+\frac{1}{N_1+1}\Big].
\end{aligned}
\end{equation}
Replacing $r^{(i)}(p,\tau_0)$ with the unit maximum $\max_{p\in u} r^{(i)}(p)$ preserves tuple-level exchangeability and yields simultaneous spatial-unit coverage by the identical rank argument.
\end{proof}

\begin{proof}[Proof of Theorem~2]
Condition on $\mathcal{D}_{\mathrm{cal}}^{(1)}$ so that $\hat q_{1-\alpha}$ and the calibrated radii $U_\alpha(\cdot)$ are fixed functions of a single tuple. For each tuple $i\in\{1,\dots,N_2\}$ in $\mathcal{D}_{\mathrm{cal}}^{(2)}$ and the test tuple, define the nondecreasing right-continuous envelope $\tilde L^{(i)}(\delta)=\sup_{\delta'\le\delta} L^{(i)}(\delta')\in[0,1]$ for $\delta\in\mathbb{R}$, with the convention $L^{(i)}(-\infty)=\tilde L^{(i)}(-\infty)=0$ (no pixels accepted) and $L^{\mathrm{test}}(\delta)\le\tilde L^{\mathrm{test}}(\delta)$ everywhere. Because $\mathcal{D}_{\mathrm{cal}}^{(2)}\cup\{\mathbf{W}^{\mathrm{test}}\}$ are exchangeable and $\tilde L^{(i)}(\cdot)$ depends only on $\mathbf{W}^{(i)}$ and quantities fixed by $\mathcal{D}_{\mathrm{train}}\cup\mathcal{D}_{\mathrm{val}}\cup\mathcal{D}_{\mathrm{cal}}^{(1)}$, the envelopes $\{\tilde L^{(i)}\}_{i=1}^{N_2}\cup\{\tilde L^{\mathrm{test}}\}$ are conditionally exchangeable given $\mathcal{D}_{\mathrm{cal}}^{(1)}$.

Define $\bar L_{N_2}(\delta)=N_2^{-1}\sum_{i=1}^{N_2}\tilde L^{(i)}(\delta)$ and the $(N_2+1)$-tuple average $\bar L_{N_2+1}(\delta)=\frac{1}{N_2+1}\big(\sum_{i=1}^{N_2}\tilde L^{(i)}(\delta)+\tilde L^{\mathrm{test}}(\delta)\big)$. Let $\Delta_{\mathrm{all}}$ denote the finite set of all radii observed on $\mathcal{D}_{\mathrm{cal}}^{(2)}\cup\{\mathbf{W}^{\mathrm{test}}\}$ (note $\Delta_{\mathrm{cal}}\subseteq\Delta_{\mathrm{all}}$), and define the permutation-invariant threshold
\begin{equation}
\hat\delta_{\mathrm{sym}}=\max\Big(\{-\infty\}\cup\big\{\delta\in\Delta_{\mathrm{all}}:\bar L_{N_2+1}(\delta)\le\varepsilon_{\mathrm{risk}}\big\}\Big).
\end{equation}
By construction, $\bar L_{N_2+1}(\hat\delta_{\mathrm{sym}})\le\varepsilon_{\mathrm{risk}}$ holds on every realization (since $\bar L_{N_2+1}(-\infty)=0\le\varepsilon_{\mathrm{risk}}$). Meanwhile, the algorithm returns $\hat\delta=\max\{\delta\in\Delta_{\mathrm{cal}}:\frac{N_2}{N_2+1}\bar L_{N_2}(\delta)+\frac{1}{N_2+1}\le\varepsilon_{\mathrm{risk}}\}$ when this feasible set is non-empty, and $\hat\delta=-\infty$ otherwise. Because $\tilde L^{\mathrm{test}}(\delta)\le 1$, any feasible $\delta\in\Delta_{\mathrm{cal}}$ satisfies $\bar L_{N_2+1}(\delta)\le\frac{N_2}{N_2+1}\bar L_{N_2}(\delta)+\frac{1}{N_2+1}\le\varepsilon_{\mathrm{risk}}$; hence $\hat\delta\le\hat\delta_{\mathrm{sym}}$ deterministically across all realizations (trivially when $\hat\delta=-\infty$). Following Angelopoulos et al.~\cite{angelopoulos2024crc}, monotonicity of $\tilde L^{\mathrm{test}}$ and conditional exchangeability of the $N_2+1$ tuples yield
\begin{equation}
\begin{aligned}
\mathbb{E}\big[L^{\mathrm{test}}(\hat\delta)\mid\mathcal{D}_{\mathrm{cal}}^{(1)}\big]
&\le\mathbb{E}\big[\tilde L^{\mathrm{test}}(\hat\delta_{\mathrm{sym}})\mid\mathcal{D}_{\mathrm{cal}}^{(1)}\big]\\
&=\mathbb{E}\big[\bar L_{N_2+1}(\hat\delta_{\mathrm{sym}})\mid\mathcal{D}_{\mathrm{cal}}^{(1)}\big]\le\varepsilon_{\mathrm{risk}}.
\end{aligned}
\end{equation}
Taking total expectation over $\mathcal{D}_{\mathrm{cal}}^{(1)}$ completes the proof.
\end{proof}

\begin{proof}[Proof of Proposition~1]
For each tuple $i\in\{1,\dots,N_1\}$ in $\mathcal{D}_{\mathrm{cal}}^{(1)}$ and the test tuple, let $\ell^{(i)}(q)=P^{-1}\sum_p\mathbb{I}(r^{(i)}(p)>q)\in[0,1]$ over the $P=THW$ space--time pixels, and $\bar\ell_{N_1}(q)=N_1^{-1}\sum_{i=1}^{N_1}\ell^{(i)}(q)$. If $\alpha<\frac{1}{N_1+1}$, the feasibility set $\{q:\frac{N_1}{N_1+1}\bar\ell_{N_1}(q)+\frac{1}{N_1+1}\le\alpha\}$ is empty, so $\hat q=+\infty$ accepts all residuals ($\ell^{\mathrm{test}}(+\infty)=0\le\alpha$) trivially.

Assume now that $\alpha\ge\frac{1}{N_1+1}$, and define the symmetric average $\bar\ell_{N_1+1}(q)=\frac{1}{N_1+1}\big(\sum_{i=1}^{N_1}\ell^{(i)}(q)+\ell^{\mathrm{test}}(q)\big)$ together with $\hat q_{\mathrm{sym}}=\inf\{q:\bar\ell_{N_1+1}(q)\le\alpha\}$. Because $U+\eta\ge\eta>0$ and $\|\hat x-x\|_1\le C$, every residual $r^{(i)}(p)$ is finite; thus for sufficiently large $q$, both $\bar\ell_{N_1}(q)=0$ and $\bar\ell_{N_1+1}(q)=0$, making both feasible sets non-empty when $\alpha\ge\frac{1}{N_1+1}$. Moreover, each $\ell^{(i)}$ is non-increasing and right-continuous in $q$, so $\bar\ell_{N_1+1}$ is non-increasing and right-continuous, ensuring that $\hat q_{\mathrm{sym}}$ is attained with $\bar\ell_{N_1+1}(\hat q_{\mathrm{sym}})\le\alpha$. Because the $N_1{+}1$ tuples are exchangeable and $\hat q_{\mathrm{sym}}$ is invariant under their permutations (writing $\ell^{(N_1+1)}:=\ell^{\mathrm{test}}$),
\begin{equation}
\begin{aligned}
\mathbb{E}\big[\ell^{\mathrm{test}}(\hat q_{\mathrm{sym}})\big]
&=\mathbb{E}\Big[\frac{1}{N_1+1}\sum_{i=1}^{N_1+1}\ell^{(i)}(\hat q_{\mathrm{sym}})\Big]\\
&=\mathbb{E}\big[\bar\ell_{N_1+1}(\hat q_{\mathrm{sym}})\big]\le\alpha.
\end{aligned}
\end{equation}
For the algorithm's threshold $\hat q=\inf\{q:\frac{N_1}{N_1+1}\bar\ell_{N_1}(q)+\frac{1}{N_1+1}\le\alpha\}$, since $\ell^{\mathrm{test}}(q)\le 1$, every $q$ feasible for $\hat q$ also satisfies $\bar\ell_{N_1+1}(q)\le\frac{N_1}{N_1+1}\bar\ell_{N_1}(q)+\frac{1}{N_1+1}\le\alpha$; hence $\hat q_{\mathrm{sym}}\le\hat q$. By monotonicity of $\ell^{\mathrm{test}}$, $\ell^{\mathrm{test}}(\hat q)\le\ell^{\mathrm{test}}(\hat q_{\mathrm{sym}})$, and taking expectations gives $\mathbb{E}[\ell^{\mathrm{test}}(\hat q)]\le\alpha$ under arbitrary intra-video spatial dependence. Setting $r^{(i)}(p)=\|\hat x^{(i)}(p)-x^{(i)}(p)\|_1$ yields the score-free constant interval as an immediate special case.
\end{proof}

\section{Score Coefficients and Directional Probes}

\subsection{Learned Ridge Coefficients}
As described in Section~\ref{sec:ubv}, $U_{\mathrm{BV}}$ standardizes the seven ensemble and null-space-projected mean features from Eq.~\eqref{eq:features} using validation-split z-scores and fits a non-negative ridge predictor ($\ell_2$ penalty $1.0$, $w_{1:7}\ge 0$, unconstrained intercept $w_0$) to the pixel-vector $\ell_1$ error $\|\hat x^{(0)}(p)-x(p)\|_1$ on a $500$k-pixel $\mathcal{D}_{\mathrm{val}}$ subsample. Table~\ref{tab:ubv_coeffs} reports the learned weights and intercepts across all four domains.

\begin{table}[htbp]
\centering
\caption{Learned non-negative ridge weights and intercepts $w_0$ for $U_{\mathrm{BV}}$ across domains (columns correspond to Eq.~\eqref{eq:features} features).}
\label{tab:ubv_coeffs}
\begin{tabular}{lcccccccc}
\toprule
Domain & $V_{\mathrm{null}}$ & $\|\tilde{\mathbf{X}}\|_2$ & $\|\nabla\tilde{\mathbf{X}}\|_2$ & $\Delta_t\tilde{\mathbf{X}}$ & $\mathrm{std}_{3\times 3}$ & $V_{\mathrm{raw}}$ & $\mathrm{Avg}_{7\times 7}$ & $w_0$ \\
\midrule
REDS $4\times$ & 0.0089 & 0.0072 & 0.0092 & 0.0031 & 0.0045 & 0.0149 & 0.0233 & 0.1127 \\
Blur & 0.0075 & 0.0000 & 0.0000 & 0.0025 & 0.0000 & 0.0311 & 0.0071 & 0.0903 \\
Bicubic & 0.0281 & 0.0000 & 0.0000 & 0.0039 & 0.0000 & 0.0285 & 0.0069 & 0.1163 \\
Synthetic & 0.0130 & 0.0009 & 0.0000 & 0.0000 & 0.0000 & 0.0140 & 0.0011 & 0.0097 \\
\bottomrule
\end{tabular}
\end{table}

Consistent with the invariance noted in Section~\ref{sec:ubv}, exactly three feature groups---$V_{\mathrm{null}}$, $V_{\mathrm{raw}}$, and the $7\times 7$ spatial gradient envelope $\mathrm{Avg}_{7\times 7}(\|\nabla\tilde{\mathbf{X}}\|_2)$---receive strictly positive weight across every domain. On REDS $4\times$, all seven features contribute positively, led by the gradient envelope ($0.0233$) and full-space spread $V_{\mathrm{raw}}$ ($0.0149$), reflecting localized halo and texture errors. Under Gaussian blur and bicubic downsampling, single-pixel mean gradients and $3\times 3$ dispersion vanish while $V_{\mathrm{raw}}$, $V_{\mathrm{null}}$, temporal frame differences, and the $7\times 7$ envelope carry the weight, explaining the ablation trends in Table~\ref{tab:ablate}. On synthetic sequences, weights concentrate on $V_{\mathrm{raw}}$ ($0.0140$) and $V_{\mathrm{null}}$ ($0.0130$), aligning with the smaller bias share above the noise floor.

\subsection{Directional Probes}
To examine whether decomposing the Hutchinson JVP sensitivity map $\mathcal{S}$ along local motion trajectories can isolate temporal displacement errors (Section~\ref{sec:boundary}), we pair $\mathcal{S}$ with RAFT optical flow $\mathbf{u}_t=(u_{t,x},u_{t,y})$~\cite{teed2020raft} on synthetic sequences to define two diagnostic probes: a motion probe measuring warped temporal sensitivity differences,
\begin{equation}
\mathcal{R}_{\mathrm{mot}}(p,t)=\big|\mathcal{S}_{t+1}(p+\mathbf{u}_t(p))-\mathcal{S}_t(p)\big|,
\end{equation}
and a texture probe extracting the spatial-gradient component orthogonal to the flow vector,
\begin{equation}
\begin{aligned}
\mathcal{R}_{\mathrm{tex}}(p,t)&=\big|\nabla\mathcal{S}_t(p)\cdot\mathbf{u}_t^\perp(p)\big|,\\
\mathbf{u}_t^\perp(p)&=\frac{(-u_{t,y}(p),u_{t,x}(p))}{\|\mathbf{u}_t(p)\|_2},
\end{aligned}
\end{equation}
with $\mathcal{R}_{\mathrm{tex}}(p,t)=0$ whenever $\|\mathbf{u}_t(p)\|_2=0$. Under the synthetic evaluation protocol of Table~\ref{tab:probe}, $\mathcal{R}_{\mathrm{mot}}$ and $\mathcal{R}_{\mathrm{tex}}$ achieve global null-label AUROCs of $0.832$ and $0.818$, texture AUROCs of $0.922$ and $0.886$, and motion AUROCs of only $0.485$ and $0.458$---all trailing $\mathcal{S}$ ($0.900$ / $0.985$ / $0.483$) and $U_{\mathrm{BV}}$ ($0.945$ / $0.995$ / $0.494$). Thus, even flow-aligned directional derivatives of $\mathcal{S}$ remain purely diagnostic and do not resolve temporal displacement errors, reinforcing the need for explicit motion-aware uncertainty modeling.

\end{document}